\documentclass[letterpaper]{article} 
\usepackage[preprint]{aaai2027}  
\usepackage[hyphens]{url}  
\usepackage{tikz}
\usepackage{graphicx} 
\usepackage{natbib}  
\usepackage{caption} 
\usepackage{algorithm}
\usepackage{algorithmic}

\usepackage{siunitx}
\DeclareRobustCommand{\CIwidth}[1]{{\normalfont\scriptsize$\pm$#1}}
\usepackage{newfloat}
\usepackage{listings}
\DeclareCaptionStyle{ruled}{labelfont=normalfont,labelsep=colon,strut=off} 
\floatstyle{ruled}
\newfloat{listing}{tb}{lst}{}
\floatname{listing}{Listing}

\usepackage{booktabs}

\newcommand{\llm}{Qwen3.8-27B}          
\newcommand{\M}{\widehat{M}}
\newcommand{\Mtrue}{M^{*}}
\usepackage{amsthm}
\theoremstyle{definition}
\newtheorem{definition}{Definition}

\title{Do LLMs Need a Domain? Learning Action Models for Generalized Planning}
\author{Yarin Benyamin, Shahaf S. Shperberg, Roni Stern}
\affiliations{
    The Faculty of Computer Science and Information\\
    Ben-Gurion University of the Negev\\
    bnyamin@post.bgu.ac.il, shperbsh@bgu.ac.il, roni.stern@gmail.com
}

\begin{document}

\maketitle

\begin{abstract}
In generalized planning, one program generates plans for many instances in a domain. Prior work shows that large language models (LLMs) can synthesize such programs from a few training problems and a hand-written PDDL domain model. The model describes the actions to the LLM, and a validator checks candidate plans against it. Writing such a model requires expert knowledge of the dynamics, but solutions to training problems may be recorded as trajectories with the state after each action. We ask whether a model learned from these trajectories can replace the hand-written domain model during LLM-based program synthesis. We compare models from four action model learning methods with LLM-written models from the same fully observed trajectories and with the LLM using the trajectories alone. We report on seven benchmark domains with anonymized names to remove familiar cues. We measure coverage, the fraction of test problems solved within a time limit. With Qwen3.8-27B, an open-weight LLM, programs synthesized from trajectories alone solved 77\% of test problems, versus 87\% with the hand-written domain model. Models from three of the four learners raised coverage in domains whose dynamics they could express. The two that could express all seven domains recovered most of the gap to the hand-written domain model, with gains even on the problems hardest for a classical planner. In contrast, domain models that Qwen3.8-27B wrote from the same trajectories roughly halved coverage. With a stronger LLM, Claude Opus 5.5, models from one of these learners still raised coverage in both domains tested. For Qwen3.8-27B, coverage was higher when validation accepted a smaller share of invalid training plans, even when the models had many unnecessary preconditions. This suggests judging learned models by whether the plans they accept are valid, not only by how well they match the hand-written domain model.
\end{abstract}

\section{Introduction}
\label{sec:intro}

A planning problem specifies a set of objects, such as the packages, trucks, and locations of a logistics problem, together with an initial state and a goal.
A classical planner searches for a valid plan: a sequence of actions that can be executed from the initial state and reaches the goal.
The planner must repeat this search for every new problem.
The search can become slow as problems grow, because each added object creates new ways to apply each action and new states to explore.
Generalized planning instead seeks one solution for a whole domain, the family of problems that share the same actions \cite{srivastava2011new,jimenez2019review}.
Such a solution, called a \emph{generalized plan}, can be a program that takes any problem of the domain as input and returns a plan for it.
A planner thus solves one problem at a time, whereas a generalized plan is built once and then applied to every problem of the domain.
A generalized plan is useful only if it keeps returning valid plans within a time limit on problems with more objects than those it was built from.

Recent work shows that large language models (LLMs) can synthesize such programs from a few training problems and a hand-written domain model.
The domain model, written in the Planning Domain Definition Language (PDDL), specifies when each action can be applied (its preconditions) and how it changes the state (its effects).
In the pipeline of \citet{silver2024generalized}, the LLM reads the domain model and writes a Python program that maps a problem's objects, initial state, and goal to a plan.
The pipeline runs the program on the training problems, validates the returned plans against the domain model, and reports each failure to the LLM, which revises the program.
We use the extension of this pipeline by \citet{stein2025improved}, in which the LLM refines a pseudocode strategy on the training problems before writing code, and the pipeline keeps the best of several candidate programs.
Once synthesized, the selected program returns plans for new problems without further LLM calls.

Both pipelines rely on a correct, hand-written domain model, which we call the \emph{true domain}.
The true domain serves both as part of the prompt, specifying action preconditions and effects, and as the model used to validate candidate plans and provide targeted feedback about failures.
An LLM that checks its own plan can overlook an invalid action \cite{stechly2025self}.
An external validator avoids this error: it checks each action against the domain model and tests whether the final state satisfies the goal \cite{kambhampati2024llmmodulo}.
Writing a correct domain model, however, requires expert knowledge of the system's dynamics.
Without one, the LLM must both infer the dynamics and validate its own plans.
Yet the LLM need not infer the dynamics from nothing: execution logs can record trajectories, the actions taken and the state after each action.
We assume the domain signature (the type, predicate, and action declarations) is known, but not the preconditions and effects.
We ask whether an LLM can synthesize a planning program from such trajectories, and whether a model of the actions learned from the same trajectories increases the fraction of test problems the program solves.

Action model learning (AML) infers such models from trajectories \cite{jimenez2012review,macq}, in some cases even when few of the intermediate states are observed \cite{yang2007learning,aineto2019learning}.
This paper replaces the true domain with a learned action model in both of its roles.
The learned model describes the actions to the LLM and validates candidate plans on the small training problems, which guides debugging and program selection.
At test time, the selected program generates plans for new problems without consulting the learned model.
A learned model can err in two ways during synthesis: accepting an invalid plan lets a wrong program pass the training checks, and rejecting a valid plan discards a correct one.
We test whether a learned model helps despite these errors, using the pipeline of \citet{stein2025improved} and four action model learners.
SAM \cite{juba2021safe} is designed to return a model that accepts only valid plans, OffLAM \cite{lamanna2025lifted} is designed for partially observed trajectories, NOLAM \cite{lamanna2024action} for noisy ones, and ROSAME \cite{xi2024neuro} learns by gradient descent from probabilistic state descriptions.
We compare the learned models with three other \emph{model sources}, that is, ways to obtain an action model: the true domain and two that need no learner.
In the trajectory-only baseline, the LLM takes over both roles of the domain model.
In the other, the LLM writes the domain model itself, which tests whether a dedicated learner is needed.

To compare these model sources, we measure \emph{coverage}, the fraction of test problems for which a program returns a valid plan within the time limit.
Across the seven domains of \citet{silver2024generalized}, programs synthesized by \llm{}, an open-weight LLM, solved 76.9\% of test problems from trajectories alone and 86.7\% with the true domain.
Over all seven domains, models learned by SAM and NOLAM recovered most of this gap, with significant gains even on the problems hardest for a classical planner.
OffLAM cannot represent one domain, but on the other six its models gave coverage as high as with the true domain.
ROSAME's models raised coverage in only three domains, and domain models written by the LLM itself roughly halved it.
We repeated the comparison with a stronger LLM, Claude Opus~5.5, for SAM and for domain models written by Opus, in the two domains where \llm{} did worst from trajectories alone.
Compared with trajectories alone, SAM's models raised coverage in both domains, whereas the Opus-written models raised it in one domain and lowered it in the other.
In the \llm{} experiments, model sources for which a smaller fraction of the plans accepted during synthesis was invalid had higher mean coverage, even when their models had preconditions absent from the true domain.

\section{Background}
\label{sec:background}

This section defines the problem that the introduction poses, then reviews the work we build on: AML and LLM program synthesis for generalized planning.

\subsection{Problem Definition}
\label{sec:problem}

Our problem builds on classical planning in lifted STRIPS \cite{fikes1971strips}, with typing and negative preconditions as in PDDL \cite{mcdermott1998pddl}.

\begin{definition}[Domain model and problem]
\label{def:planning}
A \emph{domain model} is a pair $\langle D,M\rangle$ of a domain signature $D$ and an action model $M$.
The \emph{domain signature} $D=\langle\mathcal{T},F,\mathcal{A}\rangle$ consists of finite sets of types $\mathcal{T}$, of predicates $F$ with typed arguments, and of action names $\mathcal{A}$ with typed parameters.
The \emph{action model} $M$ assigns each action $a\in\mathcal{A}$ a precondition $\mathit{pre}(a)$, a set of \emph{literals} (atoms and negated atoms), and its \emph{effects}, an add list $\mathit{add}(a)$ and a delete list $\mathit{del}(a)$, two sets of atoms.
These atoms apply predicates in $F$ to parameters of $a$.
A \emph{problem} of $D$ is a tuple $P=\langle O,I,G\rangle$, where $O$ is a finite set of typed objects.
A \emph{ground atom} applies a predicate in $F$ to objects in $O$ of matching types, and a \emph{state} is a set of ground atoms, those that are true.
The initial state $I$ is a state, and the goal $G$ is a set of ground atoms.
\end{definition}

Grounding an action $a$ replaces its parameters with objects in $O$ of matching types and yields a \emph{ground action}, whose precondition and effects are grounded in the same way.
A ground action is \emph{applicable} in a state $s$ under $M$ if $s$ contains every atom of its precondition and no atom that its precondition negates.
Applying it yields the state $(s\setminus\mathit{del})\cup\mathit{add}$, where $\mathit{add}$ and $\mathit{del}$ are its ground add and delete lists.
A \emph{plan} for $P$ under $M$ is a sequence of ground actions $a_1,\dots,a_n$ such that, starting from $s_0=I$, each $a_i$ is applicable in $s_{i-1}$ and yields $s_i$, and $G\subseteq s_n$.
The plan's \emph{trajectory} is $\langle s_0,a_1,s_1,\dots,a_n,s_n\rangle$.

Generalized planning seeks a single solution for many problems of a domain \cite{jimenez2019review}.
A \emph{generalized plan} for a domain signature $D$ is a program $\pi$ that takes a problem $P$ of $D$ and either returns a sequence of ground actions or returns nothing.
Unlike a domain-independent planner, which takes a domain model as input, a generalized plan is built for one domain and takes only the problem.
We study how to build a generalized plan when the action model is unknown and the only evidence about it is a set of trajectories.

\begin{definition}[Generalized planning from trajectories]
\label{def:problem}
An instance is a tuple $\langle D,\Mtrue,\mathcal{X},\mathcal{P},t\rangle$ of a domain signature $D$, the \emph{true action model} $\Mtrue$ of the system, training data $\mathcal{X}$, a finite set $\mathcal{P}$ of test problems of $D$, and a time limit $t$.
A plan is \emph{valid} if it is a plan under $\Mtrue$.
The training data $\mathcal{X}=\{\langle P_i,\tau_i\rangle\}_{i=1}^{k}$ consist of $k$ training problems of $D$, each with the trajectory $\tau_i$ of a valid plan for $P_i$.
A program $\pi$ \emph{solves} a problem $P\in\mathcal{P}$ if, run on $P$, it returns a valid plan for $P$ within time $t$.
The task is to compute a program that solves as many test problems as possible:
\[
\begin{array}{ll}
\max_{\pi} & \bigl|\{P\in\mathcal{P} : \pi \text{ solves } P\}\bigr|\\
\text{s.t.} & \pi \text{ is computed from } D \text{ and } \mathcal{X} \text{ only.}
\end{array}
\]
\end{definition}

The training trajectories are thus fully observed and noise-free: each lists every state exactly as $\Mtrue$ produces it.
Test problems may have many more objects than training problems.
The LLM pipelines of \citet{silver2024generalized} and \citet{stein2025improved} solve a related problem where the solver receives the training problems and a hand-written PDDL domain model, the \emph{true domain} $\langle D,\Mtrue\rangle$.
Our problem withholds $\Mtrue$: the dynamics must be learned from trajectories.

\subsection{Action Model Learning}
\label{sec:aml}

In AML, an \emph{action model learner} infers the preconditions and effects of actions from observations of their execution. As in Definition~\ref{def:problem}, we assume that the learner is given the domain signature $D$, that is, the type, predicate, and action declarations. The trajectories in $\mathcal{X}$ supply examples of ground actions together with the states before and after each action. From these transitions, the learner infers an action model $\M$ that assigns preconditions and add and delete effects to the declared actions. Learning is \emph{offline} when the trajectories are fixed in advance and the learner cannot execute additional actions to resolve ambiguities.

\emph{SAM} \cite{juba2021safe} learns from fully observed transitions in deterministic domains. Its safety guarantee also assumes that distinct parameters of a ground action are bound to distinct objects. Under these assumptions, every plan valid under the learned model is valid under $\Mtrue$. SAM retains candidate preconditions that held before every observed execution of the action. 
With few observations, SAM may keep an unnecessary precondition and reject valid plans.

\emph{OffLAM} \cite{lamanna2025lifted} learns from partially observed trajectories and maintains, for each action, the preconditions and effects that are certain and those that are still possible.
We use its default output, which keeps as preconditions both the certain and the still possible ones, and only the certain effects.
OffLAM assumes that actions have no negative preconditions, so its models contain none.

\emph{NOLAM} \cite{lamanna2024action} allows noise in the observations: a recorded truth value can differ from the actual one. For each action and candidate atom, NOLAM estimates from the observations the joint probability of the atom’s roles as a precondition and as an effect.

\emph{ROSAME} \cite{xi2024neuro} learns a lifted action model by gradient descent from action sequences and probabilistic state predictions. Each prediction gives the probability that an atom is true. Like OffLAM, ROSAME learns only positive preconditions.

Of the four learners, only SAM provides a formal safety guarantee under its assumptions. A plan accepted by any of the other three may be invalid under $\Mtrue$. All four learners can reject valid plans.
In our pipeline, a learned model checks the plans proposed during synthesis and should accept as few invalid plans as possible. At test time, we measure the coverage of the synthesized program, not the action model.

\subsection{Program Synthesis for Generalized Planning}
\label{sec:synthesis}

An LLM can generate a plan for a single problem or write a program that solves many problems in the same domain.
Early LLMs often struggled to generate executable plans directly \cite{valmeekam2023planning}.
More recent reasoning models have achieved coverage competitive with leading classical planners on benchmarks derived from the International Planning Competition (IPC) \cite{correa2025frontier}.

An LLM can also delegate planning to external tools.
In LLM+P, the LLM translates a natural-language problem into PDDL for a classical planner to solve \cite{liu2023llmp}.
In Planning Copilot, the LLM can select and run a planner and invoke a validator to check the resulting plan \cite{benyamin2025copilot}.

Other approaches use LLMs to write code that guides or implements parts of the search.
\citet{tuisov2026successor} generate a heuristic for an individual problem given its initial state, successor generator, and goal test.
\citet{correa2025heuristics} generate heuristics for an entire domain and select one on training problems for reuse on unseen problems.
\citet{katz2024thought} have the LLM write code that generates successor states and tests for the goal.
A person checks the code and tells the LLM what to fix.
\citet{cao2026automating} automate this feedback with unit tests.
The resulting code can be reused across the domain, but a planner still searches for a plan on each problem.

A generalized planning program takes a problem as input and returns a plan.
Generalized plans can be synthesized by searching over programs or policies \cite{srivastava2011new,yang2022pg3}.
LLMs can also synthesize these programs from a PDDL domain and a small set of example problems.
\citet{silver2024generalized} ask an LLM to summarize the domain, propose a natural-language strategy, and implement it as a Python program whose entry function maps the objects, initial state, and goal of a problem to a plan.
The pipeline executes the program on training problems and uses VAL \cite{howey2004val} to validate the resulting plans.
Exceptions, timeouts, and validation failures are provided to the LLM for a bounded number of revisions.

\citet{stein2025improved} extend this approach by explicitly refining the strategy before code generation. 
The LLM first expresses the strategy as pseudocode, follows it on training problems, and reflects on validation failures to revise the pseudocode \cite{shinn2023reflexion}. 
The refined strategy is then used to generate several programs, which are independently revised using execution and validation feedback.

Both LLM-based synthesis procedures assume a hand-written domain model.
Researchers have learned planning domains from natural-language descriptions using automated extraction \cite{lindsay2017framer} or LLMs that generate and refine PDDL \cite{guan2023leveraging}.
LLMs can also learn or refine a domain through interaction with the environment \cite{mahdavi2024leveraging,zhu2025language} or from a single demonstration \cite{huang2026one}.
A related approach is WorldCoder~\cite{tang2024worldcoder}, where the LLM writes the environment's transition and reward functions as a program from the agent's own interactions, and then solves each task by searching with that program. In our setting, the LLM instead synthesizes a program that directly returns plans without search, while the learned action model is used only to validate candidate plans during synthesis.

\citet{oswald2024large} evaluate LLM-generated domains by checking whether sampled plans valid under the generated domain are also valid under the reference domain and vice versa.
We investigate how plan validation errors during program synthesis relate to the test coverage of the resulting programs.
In our experiments with \llm{}, models that accepted invalid training plans almost always lowered coverage, whereas models that ruled out many applicable actions could still improve it.

\section{Generalized Planning with AML}
\label{sec:method}

\begin{figure}[tb]
\centering
\begin{tikzpicture}[
  every node/.style={font=\footnotesize,align=center},
  box/.style={draw=black!60,rounded corners=2pt,inner sep=4pt},
  shared/.style={box,fill=black!12,text width=2.75cm},
  lane/.style={box,text width=2.75cm},
  flow/.style={->,>=stealth,semithick},
  note/.style={font=\scriptsize\bfseries,sloped,pos=0.25}]
\node[box,fill=black!12,text width=6.65cm] (input) at (0,0) {\textbf{Training problems and trajectories}};
\node[lane] (modelA) at (-1.95,-1.15) {\textbf{Learn PDDL model}};
\foreach \k/\x/\check/\side/\dx/\notepos in {A/-1.95/{A. VAL check}/west/-0.25/above,B/1.95/{B. LLM check}/east/0.25/below} {
  \node[shared] (strategy\k) at (\x,-2.25) {\textbf{Write strategy\\in pseudocode}};
  \node[shared] (plans\k) at (\x,-3.45) {\textbf{Follow strategy\\to propose plans}};
  \node[lane] (first\k) at (\x,-4.50) {\textbf{\check}};
  \node[shared] (policy\k) at (\x,-5.70) {\textbf{Generate programs\\from selected strategy}};
  \node[shared] (evaluate\k) at (\x,-7.00) {\textbf{Run programs on\\training problems}};
  \node[lane] (check\k) at (\x,-8.05) {\textbf{\check}};
  \node[shared] (select\k) at (\x,-9.05) {\textbf{Select a program}};
  \foreach \upper/\lower in {strategy/plans,plans/first,first/policy,policy/evaluate,evaluate/check,check/select}
    \draw[flow] (\upper\k.south) -- (\lower\k.north);
  \foreach \start/\target in {first/strategy,check/policy}
    \draw[flow] (\start\k.\side) -- ++(\dx,0) |- node[note,\notepos]{Revise} (\target\k.\side);
  \draw[semithick] (evaluate\k.\side) -- ++(\dx,0);
}
\draw[flow] (input.south -| modelA.north) -- (modelA.north);
\draw[flow] (modelA.south) -- (strategyA.north);
\draw[flow] (input.south -| strategyB.north) -- (strategyB.north);
\end{tikzpicture}

\caption{Training with a learned action model (A) or from trajectories alone (B). The LLM first follows its pseudocode strategy to propose plans for the six training problems, then generates programs and runs them on the same problems. Both stages use the same plan check: in A, VAL checks plans against the learned model; in B, the LLM simulates the actions. Shaded steps are shared.}
\label{fig:pipeline-separate}
\end{figure}
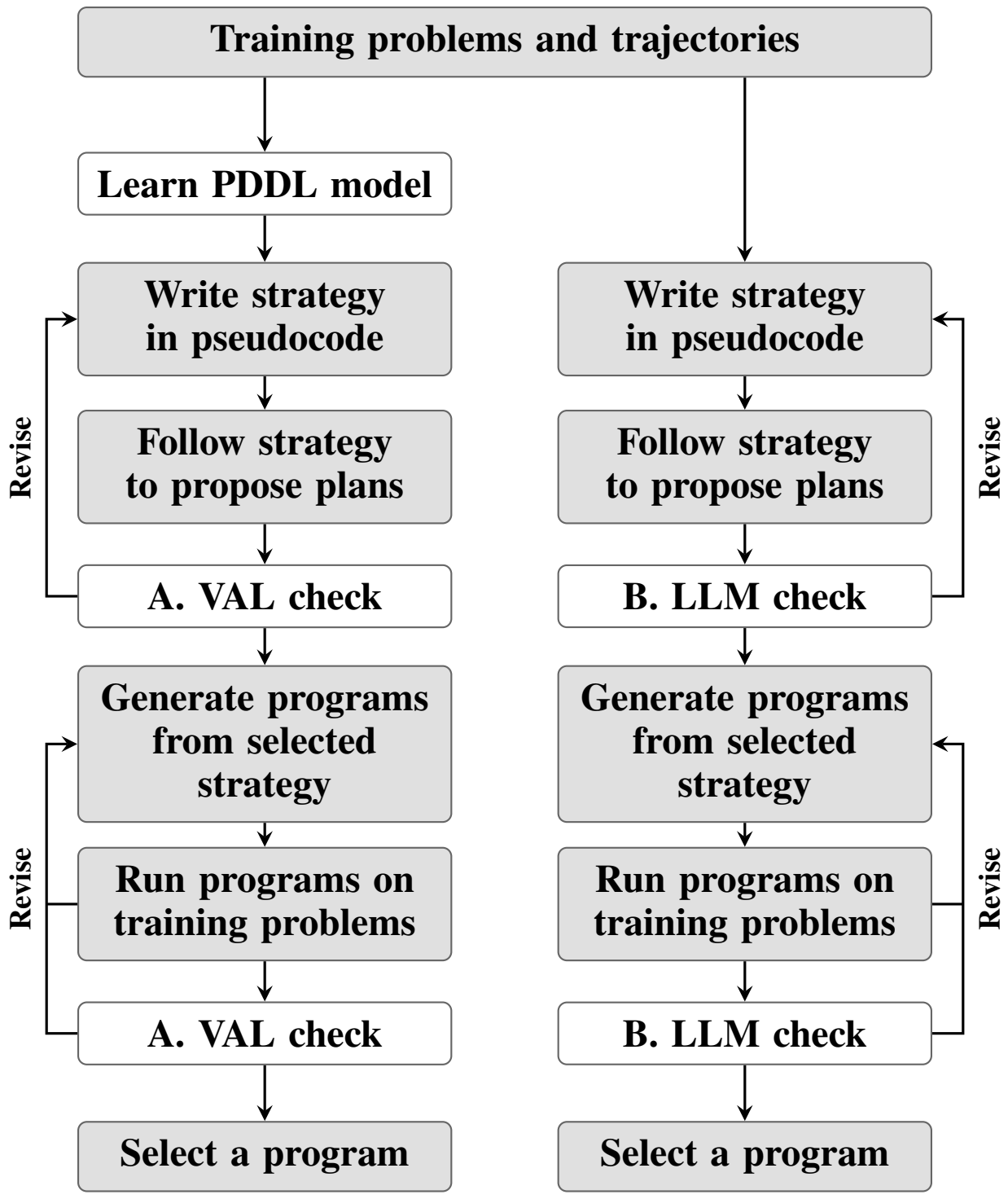

The synthesis procedure of \citet{stein2025improved} uses the true domain in two roles: it describes the actions to the LLM, and VAL checks training plans against it.
Our problem withholds the true domain, so our approach uses an action model learned from the trajectories in both roles (Figure~\ref{fig:pipeline-separate}A).
In the trajectory-only baseline, the LLM infers how the actions behave and checks plans by simulating them itself (Figure~\ref{fig:pipeline-separate}B).

In both pipelines (Figure~\ref{fig:pipeline-separate}), the LLM writes a strategy in pseudocode and follows it to propose a plan for each of the six training problems. In every condition, the strategy prompt contains the LLM's domain summary and two training problems, and the LLM can revise the strategy up to five times. The program prompt contains the domain summary and one training problem together with the plan from its training trajectory. From the selected strategy, the LLM then generates up to five candidate programs, with up to three repairs per candidate. At both stages, the pipeline checks the plans on the same six problems and stops as soon as all six pass. Otherwise, it keeps the version with the most accepted plans, breaking ties in favor of the later version. In our experiments with \llm{}, the first candidate program passed all training checks in 77\% of runs.

\textbf{Learned action model.}
The learner infers preconditions and effects for the declared actions from the transitions in the training trajectories.
Following \citet{stein2025improved}, the LLM receives the PDDL model, here $\M$ instead of $\Mtrue$, and first summarizes it in natural language.
VAL checks every training plan against $\M$ and reports the first failed precondition or unsatisfied goal condition.

A \emph{false accept} occurs when $\M$ accepts a plan that is invalid under $\Mtrue$. A false accept can allow an incorrect strategy or program to pass a training check. A \emph{false reject} occurs when $\M$ rejects a plan that is valid under $\Mtrue$, potentially causing the pipeline to discard a correct strategy or program. A model with SAM's safety guarantee can make only the latter error. Because these definitions concern the plans actually checked, a model can make neither error on the training plans even when many of its preconditions are redundant.

\textbf{No model.}
In the trajectory-only baseline, the LLM receives the domain signature and the training trajectories, each represented by its initial state and the atoms added and deleted by each action. 
From these trajectories, the LLM infers what the actions do and summarizes the domain in natural language for later prompts, as it summarizes a PDDL model when one is given. 
The pipeline executes each candidate program and reports exceptions and timeouts directly. For plans written during strategy refinement and plans returned by a program, a separate LLM call simulates the actions and checks whether the goal is reached.

\textbf{LLM-written domain.}
Instead of a dedicated learner, the LLM generates a PDDL domain from the domain signature and the same training trajectories. We check that the domain parses, that replaying each trajectory reproduces every intermediate state, and that a planner can solve the training problems under the generated model. The LLM receives feedback on failed checks and can revise the domain for up to five rounds. We stop at the first version that passes all checks; otherwise, we keep the version that passes the most, breaking ties in favor of the later version.
As with a learner's model, the LLM summarizes the retained model for later prompts, and VAL checks training plans against it.

\section{Experimental Setup}
\label{sec:setup}
To test whether a learned action model raises coverage, we synthesize programs with each model source from the same training problems and test them on larger problems.

\textbf{Domains.}
Table~\ref{tab:domains} describes the seven domains of \citet{silver2024generalized}, which we anonymize as in \citet{stein2025improved} to remove cues that familiar names could give the LLM.
Action, predicate, and type names become numbered identifiers (\texttt{action1}, \texttt{predicate1}, \texttt{type1}), objects get names unrelated to the domain, and every domain is named \texttt{puzzle}. All trajectories, models, and prompts use these names.
To check the anonymization, we asked \llm{} which benchmark each anonymized domain was; it named none correctly, although it has some knowledge of them by name.

\begin{table}[t]
\centering
\footnotesize
\setlength{\tabcolsep}{3pt}
\resizebox{\columnwidth}{!}{\begin{tabular}{@{}llcccccc@{}}
\toprule
Domain & Task & Act. & Pred. & Pre. & Neg. & Train & Test \\
\midrule
Delivery & Deliver newspapers to houses & 3 & 7 & 7 & 0 & 7--13 & 267--1{,}219 \\
Ferry & Ferry cars, one at a time & 3 & 7 & 13 & 0 & 13--20 & 189--745 \\
Gripper & Carry balls between rooms & 3 & 7 & 14 & 0 & 22--32 & 190--624 \\
Heavy & Stack items, heavier below & 2 & 5 & 5 & 0 & 3--10 & 282--3{,}486 \\
Hiking & Walk on flat cells, climb hills & 2 & 5 & 8 & 3 & 64--81 & 19k--648k \\
Miconic & Take passengers to their floors & 4 & 6 & 9 & 0 & 6--28 & 588--15k \\
Spanner & Tighten nuts, one spanner each & 3 & 6 & 9 & 0 & 14--20 & 35--122 \\
\bottomrule
\end{tabular}}
\caption{The seven domains: numbers of actions, predicates, and precondition literals (\emph{Neg.}: negated) in the true model, and ranges of object counts in the training and test problems.}
\label{tab:domains}
\end{table}

\textbf{Problems.}
A run synthesizes a program from six small training problems and tests it on 80 larger ones.
Fast Downward \cite{helmert2006fast}, a classical planner, solves each training problem in under a second with the true domain, and its plans give the training trajectories.
These six fully observed, noise-free trajectories are the only evidence about the actions for every model source except the true domain.
The test problems are harder, so that coverage shows whether a program generalizes beyond its training problems.
Since object counts mean different things across domains, we measure difficulty by the time Fast Downward needs to solve a problem with the true domain, including the time to parse the PDDL domain and problem.
The 80 test problems form four bins of 20 by this time, \emph{easy} (solved in 10--30 seconds), \emph{medium} (40--60 seconds), \emph{hard} (90--120 seconds), and \emph{unsolved} (no plan within 120 seconds).
Each domain has ten such sets of training and test problems, called \emph{folds}, and no test problem appears in two folds. Ten folds make the results depend less on one choice of training problems.
We vary the size of the instances produced by each domain's generator and keep a test problem only if two Fast Downward runs place it in the same difficulty bin.

\textbf{Model sources.}
We compare seven model sources, named as in Table~\ref{tab:silver}, which gives their coverage in each domain. \emph{No model} is the trajectory-only baseline. With \emph{LLM-PDDL}, the LLM writes its own PDDL action model from the trajectories. \emph{SAM}, \emph{OffLAM}, \emph{NOLAM}, and \emph{ROSAME} use that learner's model; they are the four offline learners in AMLGym \cite{amlgym}, a framework for evaluating action model learners. \emph{True} uses the true domain, as in \citet{stein2025improved}; our problem withholds it, so it serves only as a reference.
We set NOLAM’s observation noise to zero and break ties among equally probable hypotheses at random. We give ROSAME each observed truth value as probability 0 or 1 and otherwise use its default settings.

\textbf{LLMs and runs.}
Our main experiment uses \llm{}, an open-weight model with reasoning enabled that we run locally.
We run each domain, fold, and model source with three random seeds, one \emph{run} per seed.
The seeds change the pipeline's and the LLM's random choices but not the training problems; with LLM-PDDL, the LLM writes a new domain for each seed.
To test whether the results hold for a stronger LLM, we repeat four model sources with Claude Opus~5.5 (Section~\ref{sec:opus}).
We use Heavy and Hiking, the two domains where programs synthesized by \llm{} from trajectories alone solved the fewest test problems.
We run \llm{} with 4-bit quantization on a single NVIDIA RTX~3090 (24\,GB), using a 115K-token context window, temperature 0.6, top-$p$ 0.95, and top-$k$ 20.

\textbf{Evaluation.}
Following \citet{stein2025improved}, we allow each synthesized program 45 seconds, excluding the time required to parse the PDDL domain and problem. The program must return a plan that VAL accepts under the true domain.
Each evaluation uses one CPU core (two hardware threads of an AMD EPYC 7763) and 32\,GB of memory; a problem not completed within these limits counts as unsolved.
For each domain and seed, we average the percentage of test problems solved over the folds, and the overall mean weights the domains equally.
We report the mean coverage across three seeds and a 95\% confidence interval for that mean, from Student's $t$ distribution. This interval reflects variation across seeds on the fixed benchmark.
Since one program solves all test problems of a run, we compare model sources on runs paired by domain, fold, and seed.
A difference in mean coverage is \emph{significant} if $p<0.05$ in a two-sided paired permutation test, which asks how often random sign flips of the paired differences give a mean at least as far from zero as the observed one.

\textbf{Model metrics.}
To compare a learned model with the true domain, we use the AMLGym metrics \cite{amlgym}.
\emph{Syntactic precision} and \emph{recall} compare the learned preconditions and effects with those of the true domain: a redundant precondition or effect lowers precision, and a missing one lowers recall.
\emph{Applicability precision} is the fraction of actions allowed by the learned model that are applicable under the true domain, and \emph{applicability recall} is the fraction of truly applicable actions that the model allows.
Both are measured on the states visited by reference plans in the other nine folds.
The \emph{false plan ratio} is the percentage of the candidate training plans accepted during synthesis that are invalid.

\section{Results}
\label{sec:results}
The results first answer the two questions of the introduction: whether an LLM can synthesize programs from trajectories alone, and whether a learned action model raises their coverage (Table~\ref{tab:silver}).
Since some models raised coverage and others lowered it, we then explain the difference through the invalid training plans each model accepted and through how the programs failed.
The two subsections test how far these results extend.
Section~\ref{sec:planners} compares the programs with classical planners on the hardest test problems, and Section~\ref{sec:opus} asks whether a learned model still helps a stronger LLM.

\begin{table*}[t]
\centering
\small
\setlength{\tabcolsep}{5pt}
\begin{tabular}{@{}l SSSSSSS@{}}
\toprule
Domain & {No model} & {LLM-PDDL} & {True} & {SAM} & {OffLAM} & {NOLAM} & {ROSAME} \\
\midrule
Delivery & 86.8{\CIwidth{14.2}} & 13.3{\CIwidth{37.9}} & 100.0{\CIwidth{0.0}} & 96.8{\CIwidth{13.8}} & 99.9{\CIwidth{0.4}} & 96.7{\CIwidth{14.2}} & 83.0{\CIwidth{13.4}} \\
Ferry & 96.5{\CIwidth{13.9}} & 63.3{\CIwidth{14.3}} & 100.0{\CIwidth{0.2}} & 98.5{\CIwidth{6.5}} & 99.7{\CIwidth{1.3}} & 99.2{\CIwidth{3.0}} & 97.0{\CIwidth{6.9}} \\
Gripper & 94.0{\CIwidth{24.5}} & 66.7{\CIwidth{14.3}} & 97.5{\CIwidth{10.6}} & 99.8{\CIwidth{0.7}} & 99.7{\CIwidth{1.2}} & 96.9{\CIwidth{10.9}} & 59.8{\CIwidth{0.5}} \\
Heavy & 39.2{\CIwidth{27.0}} & 39.1{\CIwidth{28.6}} & 39.9{\CIwidth{37.8}} & 41.7{\CIwidth{18.3}} & 47.5{\CIwidth{38.4}} & 49.4{\CIwidth{8.8}} & 45.8{\CIwidth{14.5}} \\
Hiking & 47.0{\CIwidth{30.1}} & 0.0{\CIwidth{0.0}} & \bfseries 71.3{\CIwidth{15.1}} & 56.0{\CIwidth{15.1}} & 0.0{\CIwidth{0.0}} & 61.0{\CIwidth{27.6}} & 0.0{\CIwidth{0.0}} \\
Miconic & 81.0{\CIwidth{16.0}} & 64.1{\CIwidth{13.4}} & \bfseries 98.0{\CIwidth{3.3}} & 89.8{\CIwidth{4.0}} & \bfseries 94.8{\CIwidth{13.5}} & 85.8{\CIwidth{24.3}} & 81.5{\CIwidth{9.9}} \\
Spanner & 93.9{\CIwidth{13.3}} & 33.3{\CIwidth{37.9}} & 100.0{\CIwidth{0.2}} & 100.0{\CIwidth{0.0}} & 100.0{\CIwidth{0.0}} & 100.0{\CIwidth{0.0}} & 93.3{\CIwidth{28.6}} \\
\midrule
All domains & 76.9{\CIwidth{4.3}} & 40.0{\CIwidth{7.0}} & \bfseries 86.7{\CIwidth{4.7}} & \bfseries 83.2{\CIwidth{4.5}} & 77.4{\CIwidth{7.5}} & \bfseries 84.1{\CIwidth{3.2}} & 65.8{\CIwidth{6.3}} \\
Without Hiking & 81.9{\CIwidth{6.8}} & 46.7{\CIwidth{8.1}} & \bfseries 89.2{\CIwidth{4.3}} & \bfseries 87.8{\CIwidth{2.8}} & \bfseries 90.3{\CIwidth{8.8}} & \bfseries 88.0{\CIwidth{1.6}} & 76.7{\CIwidth{7.4}} \\
\bottomrule
\end{tabular}

\caption{Test problems solved (\%) by model source, averaged across four difficulty bins (mean $\pm$ 95\% CI across three seeds). Bold marks a gain over No model that is significant at $p<0.05$ in a two-sided paired permutation test over runs. OffLAM and ROSAME cannot represent Hiking's negative precondition, and their programs solved no Hiking problem. \emph{All domains} and \emph{Without Hiking}: means over the seven domains and over the six other than Hiking.}
\label{tab:silver}
\end{table*}

\textbf{Programs from trajectories alone.}
From trajectories alone, \llm{} synthesized programs that solved 76.9\% of all test problems, significantly fewer than the 86.7\% solved with the true domain (Table~\ref{tab:silver}).
This gap was small in Ferry, Gripper, and Spanner, where trajectories alone already gave 93.9\% coverage or more.
It was largest in Hiking, where trajectories alone gave 47.0\% against 71.3\% with the true domain.
In Heavy, the gap was small again, but only because every model source did poorly; none reached 50\% coverage, not even the true domain.

\textbf{Learned models.}
SAM, NOLAM, and OffLAM raised mean coverage over trajectories alone in every domain they could represent, and each gain was significant when averaged over these domains.
The three seeds of a fold share their training and test problems, so their runs are not fully independent.
When each fold counts once, by summing the paired differences of its three seeds, each of the three gains still had $p<0.05$.
All three gains remained significant after Holm's correction for the six comparisons with trajectories alone.
Within a single domain, 30 pairs of runs rarely suffice to confirm such a gain.
In Delivery, Ferry, Gripper, and Spanner, for example, the programs synthesized with and without the learned model both solved every test problem in at least 22 of these pairs, leaving at most eight that differ.
Each further seed of the experiment with \llm{} would add ten pairs per domain, at a cost of about 400 GPU-hours.
OffLAM cannot represent the negative preconditions of Hiking, but on the other six domains its models gave the highest coverage of any model source, 90.3\%, against 89.2\% with the true domain.
The true domain does not guarantee the highest coverage, because the LLM synthesizes a different program in each run, and a program that solves the training problems can still fail on test problems.
SAM and NOLAM, which can also represent Hiking, closed most of the gap to the true domain, solving 83.2\% and 84.1\% of all test problems.
Like OffLAM, ROSAME cannot represent negative preconditions, and it raised coverage in only three of the other six domains.
Domain models written by \llm{} did worse still, lowering coverage in six domains and leaving it nearly unchanged in Heavy; their programs solved only 40.0\% of all test problems.

\begin{table}[t]
\centering
\small
\setlength{\tabcolsep}{5pt}
\sisetup{table-format={2.2{\CIwidth{0.00}}}}
\resizebox{\columnwidth}{!}{
\begin{tabular}{@{}l SSSSS@{}}
\toprule
 & \multicolumn{2}{c}{Syntactic} & \multicolumn{2}{c}{Applicability} & {False plan} \\
\cmidrule(lr){2-3}\cmidrule(lr){4-5}
Source & {Prec.} & {Rec.} & {Prec.} & {Rec.} & {ratio (\%)} \\
\midrule
\multicolumn{6}{@{}l}{\emph{Hiking}} \\
No model & {--} & {--} & {--} & {--} & 36.7{\CIwidth{41.2}} \\
LLM-PDDL & 0.91{\CIwidth{0.05}} & 0.64{\CIwidth{0.05}} & 0.59{\CIwidth{0.10}} & 0.84{\CIwidth{0.10}} & 77.6{\CIwidth{13.0}} \\
SAM & 0.50{\CIwidth{0.03}} & 0.98{\CIwidth{0.04}} & 1.00{\CIwidth{0.00}} & 0.49{\CIwidth{0.07}} & 0.0{\CIwidth{0.0}} \\
OffLAM & 0.75{\CIwidth{0.06}} & 0.73{\CIwidth{0.04}} & 0.99{\CIwidth{0.00}} & 0.78{\CIwidth{0.12}} & 75.7{\CIwidth{8.6}} \\
NOLAM & 0.44{\CIwidth{0.07}} & 0.95{\CIwidth{0.11}} & 0.95{\CIwidth{0.11}} & 0.54{\CIwidth{0.10}} & 0.0{\CIwidth{0.0}} \\
ROSAME & 0.72{\CIwidth{0.12}} & 0.62{\CIwidth{0.13}} & 0.79{\CIwidth{0.24}} & 0.65{\CIwidth{0.16}} & 81.0{\CIwidth{10.8}} \\
\midrule
\multicolumn{6}{@{}l}{\emph{Delivery}} \\
No model & {--} & {--} & {--} & {--} & 8.3{\CIwidth{15.0}} \\
LLM-PDDL & 0.86{\CIwidth{0.03}} & 0.85{\CIwidth{0.01}} & 0.87{\CIwidth{0.01}} & 0.76{\CIwidth{0.04}} & 87.6{\CIwidth{27.3}} \\
SAM & 0.50{\CIwidth{0.00}} & 1.00{\CIwidth{0.00}} & 1.00{\CIwidth{0.00}} & 0.57{\CIwidth{0.00}} & 0.0{\CIwidth{0.0}} \\
OffLAM & 0.78{\CIwidth{0.00}} & 1.00{\CIwidth{0.00}} & 1.00{\CIwidth{0.00}} & 0.69{\CIwidth{0.00}} & 0.0{\CIwidth{0.0}} \\
NOLAM & 0.52{\CIwidth{0.00}} & 1.00{\CIwidth{0.00}} & 1.00{\CIwidth{0.00}} & 0.57{\CIwidth{0.00}} & 0.0{\CIwidth{0.0}} \\
ROSAME & 0.78{\CIwidth{0.01}} & 0.99{\CIwidth{0.02}} & 0.97{\CIwidth{0.06}} & 0.69{\CIwidth{0.00}} & 13.3{\CIwidth{2.8}} \\
\bottomrule
\end{tabular}
}
\caption{Model accuracy and validity of accepted training plans in Hiking and Delivery. Means with 95\% CIs across folds (AMLGym metrics) or seeds (false plan ratio).}
\label{tab:audit}
\end{table}

\begin{figure}[t]
\centering
\includegraphics[width=\columnwidth]{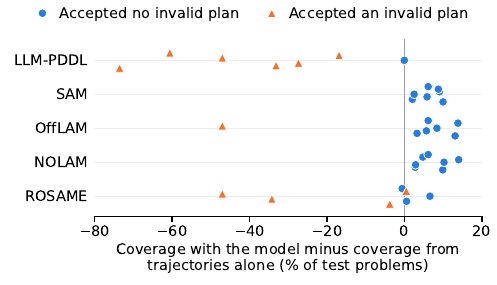}
\caption{Coverage of the programs that \llm{} synthesized with each model minus that of the programs synthesized from trajectories alone, for each combination of a model source and a domain. Within a row, the markers of the seven domains are offset from Delivery at the bottom to Spanner at the top. Triangles mark combinations in which a model accepted at least one invalid training plan during synthesis, and circles those in which none did.}
\label{fig:validation}
\end{figure}

\textbf{Training-plan validation.}
Models that accepted invalid training plans almost always lowered coverage, and nearly all others raised it, regardless of how closely they matched the true domain.
Figure~\ref{fig:validation} shows the 35 combinations of the five model sources (the four learners and the LLM) and seven domains.
In 10 of the 11 combinations in which a model accepted an invalid training plan during synthesis, coverage fell below that from trajectories alone.
In the eleventh, ROSAME in Miconic, it rose slightly, from 81.0\% to 81.5\%.
In 22 of the other 24, coverage rose, and in the remaining two it fell by less than 1\% of the test problems (Table~\ref{tab:silver}).
Table~\ref{tab:audit} compares how closely each model matched the true domain with its false plan ratio in Hiking and Delivery, where LLM-written models did worst.
SAM's and NOLAM's models of Hiking ruled out about half the applicable actions on held-out states but accepted no invalid training plan.
On the training problems, SAM's and NOLAM's models also almost never rejected a valid plan: over all seven domains, each rejected one of about 1,400 valid candidate plans.
Because the LLM proposed these plans after reading its summary of the model, the models' extra preconditions may also have kept it from proposing plans that they would reject.
Conversely, the LLM-written models had the highest syntactic precision in both domains, and OffLAM's model of Hiking had an applicability precision of 0.99, yet most training plans these models accepted were invalid.

\begin{figure*}[t]
\centering
\includegraphics[width=\textwidth]{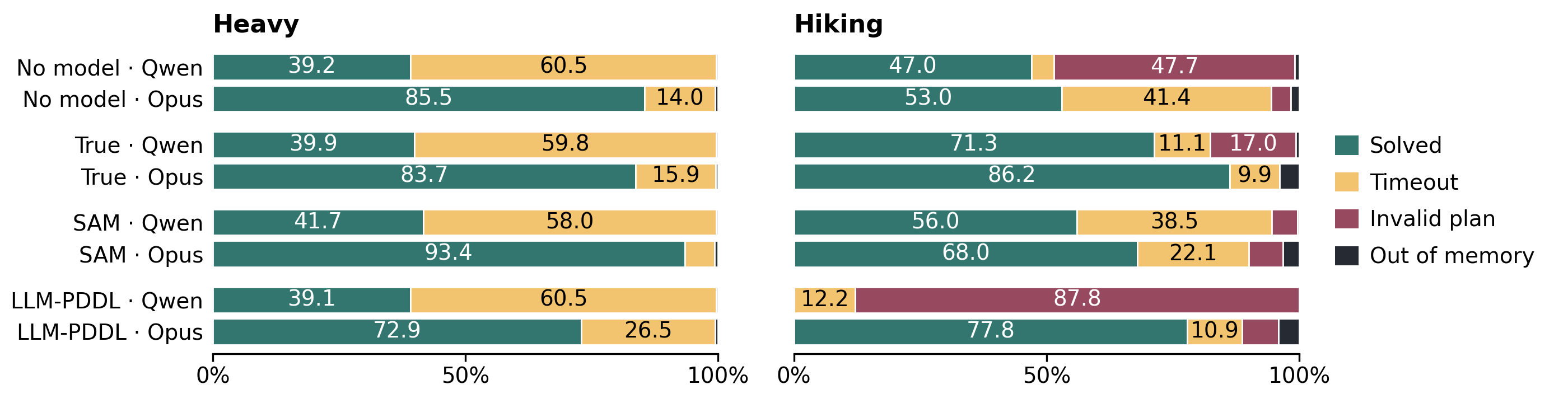}
\caption{Test outcomes in Heavy and Hiking for \llm{} (Qwen) and Claude Opus~5.5 (Opus), with 2,400 evaluations per bar. Timeouts returned no plan within 45 seconds, and invalid plans failed validation against the true domain.}
\label{fig:test-outcomes}
\end{figure*}

\textbf{How programs fail.}
Checking training plans against a model can reveal invalid plans, but a false plan ratio of zero during synthesis does not guarantee that the final program returns valid plans on the test problems, or any plan within the time limit.
In Heavy and Hiking, the two domains with the lowest coverage, programs sometimes returned invalid plans and sometimes ran out of time (Figure~\ref{fig:test-outcomes}).
In Heavy, no program synthesized by \llm{} returned an invalid plan with any model source, and even without a model, the LLM rejected all invalid training plans it checked.
The true domain raised coverage only from 39.2\% to 39.9\%.
The learned models' gains in Heavy, such as NOLAM's from 39.2\% to 49.4\%, thus cannot be explained by fewer false accepts during synthesis.
Every failure was instead a timeout or, rarely, exhausted memory, and timeouts grew with difficulty, from 33.8\% of the evaluations in the easy bin to 88.2\% in the unsolved bin without a model.

In Hiking, by contrast, programs synthesized from trajectories alone failed mostly by returning invalid plans, in 47.7\% of evaluations.
With SAM, whose model accepted no invalid training plans, invalid plans at test time fell to 5.2\% of evaluations, although 38.5\% timed out.
The models of OffLAM and ROSAME, which lack the negative preconditions of Hiking, had the opposite effect, and their programs returned invalid plans in more than 96\% of evaluations.
Without a model, the LLM’s simulation had its highest false plan ratios in Miconic (77.7\%) and Hiking (36.7\%).
These are also the two domains where the true domain raised coverage most, so a correct model helped most where the LLM's own check failed most often.

\subsection{Comparison with classical planners}
\label{sec:planners}

The difficulty bins measure how long a classical planner needs, so we next compare the programs with three planners given the true domain, bin by bin in Table~\ref{tab:planners}. In the two hardest bins, programs synthesized from trajectories alone solved far more problems than these planners. The planners are the Fast Downward configuration that defined the bins, DecStar-2023 \citep{gnad2023decstar}, winner of the IPC 2023 agile track, which scores planners by how fast they find a plan, ignoring its cost, and the agile configuration of Scorpion Maidu \citep{correa2023maidu}, joint winner of the IPC 2023 satisficing track.
While our main experiments exclude PDDL parsing to isolate the effect of the action model on program performance, the comparison with classical planners includes parsing time for both approaches. This allows us to compare their coverage under a common 45-second budget per test problem. Program synthesis and external plan validation are excluded.
We add the separately measured parsing time to the recorded program runtime. Planner times include translation and search.

\begin{table}[t]
\centering
\small
\setlength{\tabcolsep}{3pt}
\sisetup{table-format=2.1}
\begin{tabular*}{\columnwidth}{@{\extracolsep{\fill}}l S[table-format=3.1] SSS@{}}
\toprule
Method & {Easy} & {Medium} & {Hard} & {Unsolved} \\
\midrule
Program, no model & 72.6 & 64.5 & 62.6 & 58.2 \\
Program, true domain & 78.5 & 70.8 & 68.7 & 63.6 \\
Program, SAM & 78.4 & 69.0 & 67.4 & 62.0 \\
Program, NOLAM & 78.2 & 68.5 & 66.6 & 60.9 \\
\midrule
Fast Downward & 100.0 & 33.8 & 0.0 & 0.0 \\
DecStar & 92.7 & 59.6 & 17.2 & 10.8 \\
Scorpion Maidu & 24.3 & 15.0 & 14.3 & 12.9 \\
\bottomrule
\end{tabular*}
\caption{Test problems solved (\%) within 45 seconds including PDDL parsing. Domains have equal weight. Program results are means over three seeds with \llm{}. All planners use the true domain.}
\label{tab:planners}
\end{table}

The planners' coverage fell steeply with difficulty.
From the easy to the unsolved bin, it fell from 100\% to 0\% for Fast Downward and from 92.7\% to 10.8\% for DecStar (Table~\ref{tab:planners}).
Fast Downward's decline was expected, since the same configuration defined the bins and needed more than 90 seconds on the hard and unsolved problems.
DecStar and Scorpion Maidu, which did not define the bins, also solved at most 17.2\% of the problems in each of the two hardest bins.

From the easy to the unsolved bin, program coverage fell from 72.6\% to 58.2\% with trajectories alone and from 78.4\% to 62.0\% with SAM (Table~\ref{tab:planners}).
Even with parsing included, SAM and NOLAM improved mean coverage over trajectories alone in every bin.

We also compared the programs with Fast Downward using the same learned models.
In Miconic, programs synthesized with SAM and NOLAM solved 81.3\% and 77.8\% of the problems, respectively, whereas Fast Downward solved 2.1\% and 1.9\% with these models.
In Hiking, counting parsing time reduced program coverage from 56.0\% to 2.3\% with SAM and from 61.0\% to 3.3\% with NOLAM. Fast Downward solved 1.5\% and 1.1\%, respectively.

\subsection{Claude Opus results}
\label{sec:opus}
\begin{table}[t]
\centering
\small
\setlength{\tabcolsep}{2pt}
\sisetup{table-format={2.1{\CIwidth{00.0}}}}
\begin{tabular}{@{}l SSSS@{}}
\toprule
Domain & {No model} & {LLM-PDDL} & {True} & {SAM} \\
\midrule
Heavy & 85.5{\CIwidth{25.6}} & 72.9{\CIwidth{14.3}} & 83.7{\CIwidth{27.8}} & 93.4{\CIwidth{13.8}} \\
Hiking & 53.0{\CIwidth{12.4}} & \bfseries 77.8{\CIwidth{26.0}} & \bfseries 86.2{\CIwidth{24.3}} & 68.0{\CIwidth{8.7}} \\
\midrule
Average & 69.3{\CIwidth{8.1}} & 75.4{\CIwidth{6.0}} & \bfseries 84.9{\CIwidth{5.0}} & \bfseries 80.7{\CIwidth{10.3}} \\
\bottomrule
\end{tabular}

\caption{Test problems solved (\%) with Claude Opus~5.5 in Heavy and Hiking (mean $\pm$ 95\% CI across three seeds). \emph{Average} weights both domains equally. Bold marks a gain over No model that is significant at $p<0.05$ in a two-sided paired permutation test over runs.}
\label{tab:opus}
\end{table}

We asked whether a learned action model still helps when a stronger LLM synthesizes the programs.
We ran four model sources with Claude Opus~5.5: SAM and the Opus-written model compare a dedicated learner with a model written by the LLM, and trajectories alone and the true domain serve as references.
The pipeline, prompts, budgets, folds, and seeds were those of the \llm{} runs, and Opus had no access to tools.

A learned model still helped: SAM improved coverage over trajectories alone in both Heavy and Hiking (Table~\ref{tab:opus} and Figure~\ref{fig:test-outcomes}). Averaged over both domains, coverage rose significantly, from 69.3\% with trajectories alone to 80.7\% with SAM, against 84.9\% with the true domain.
The Opus-written model helped less, raising coverage in Hiking but lowering it in Heavy, for a mean of 75.4\% against 69.3\% from trajectories alone.

In Heavy, programs that Opus synthesized from trajectories alone timed out in only 14.0\% of evaluations, against 60.5\% for \llm{}, and solved 85.5\% of the problems.
SAM raised coverage to 93.4\% and had the fewest timeouts, 6.0\%, against 15.9\% with the true domain and 26.5\% with the Opus-written model.
SAM's programs may have timed out less often than those with the true domain because SAM's model adds a precondition, missing from the true domain, that keeps the weight relation from holding in both directions.

In Hiking, coverage rose from 53.0\% with trajectories alone to 68.0\% with SAM and 77.8\% with the Opus-written model, against 86.2\% with the true domain. The Opus-written model did far better than the one \llm{} wrote, whose programs solved no Hiking problem and returned invalid plans in 87.8\% of evaluations. On held-out Hiking states, the models written by \llm{} had a mean applicability precision of 0.59 (Table~\ref{tab:audit}), compared with 0.97 for the Opus-written models. Despite the anonymization, Opus named Hiking in two of six attempts to identify the domain, so prior knowledge may explain part of the Opus-written model's success. Such knowledge would help most where the LLM infers the actions itself, and so would narrow SAM's gain rather than explain it.

\section{Discussion}

Learned action models change which inputs a generalized planning system needs.
Earlier synthesis procedures were domain-independent but relied on a hand-written domain model \citep{silver2024generalized,stein2025improved}.
Here, models that SAM and NOLAM learned from six trajectories replaced that model, recovering most of its coverage gain over trajectories alone.
The programs also solved far more of the hardest test problems than three classical planners given the true domain, although synthesis time was not counted (Table~\ref{tab:planners}).

\section{Conclusions and Future Work}
\label{sec:conclusion}

Even when an LLM can synthesize programs from trajectories alone, a dedicated action model learner can improve their test coverage.
With \llm{}, SAM and NOLAM closed most of the gap to the true domain at all difficulty levels, and in the six domains it could represent, OffLAM did as well as the true domain.
How closely a model matched the true domain did not explain the results. SAM's and NOLAM's models ruled out about half the applicable actions in Delivery and Hiking, yet on the training problems they never accepted an invalid plan and almost never rejected a valid one. The LLM-written models accepted many invalid plans and did much worse. Rejecting invalid plans may thus matter more for synthesis than matching the true model exactly. Because the model that validates plans also describes the actions to the LLM, our experiments do not separate these two roles.
With Claude Opus~5.5, SAM raised coverage in both domains tested, and the LLM-written model no longer lowered mean coverage. Whether an LLM-written model raises or lowers coverage may thus depend on the LLM, and on what the LLM already knows of the domain.

We evaluated all four learners on fully observed, noise-free trajectories. How OffLAM \cite{lamanna2025lifted}, NOLAM \cite{lamanna2024action}, and PI-SAM, a version of SAM for partially observed states \cite{le2024learning}, perform during program synthesis with partial or noisy observations remains open. With such observations, a permissive model could guide synthesis and a safe model could validate candidate plans. 
Executing accepted programs in the environment would yield new trajectories, including failures, to refine the model online.
Extending the evaluation to numeric action models would test whether the same link between validation errors and coverage holds beyond classical domains.

\bibliography{references}

\end{document}